\documentclass[11pt,letterpaper]{article}
\usepackage{cam-report}
\newcommand{\ReportTitle}{Code as Memory}
\newcommand{\ReportSubtitle}{Succinct World Modeling for Long-Horizon Video Generation}
\newcommand{\ReportAuthors}{Xinyi Chen$^*$,\quad Hanxin Zhu$^*$,\quad Zhibo Chen$^\dagger$}
\newcommand{\ReportAffiliation}{University of Science and Technology of China\\{\footnotesize $^*$Equal contribution\quad $^\dagger$Corresponding author}}
\newcommand{\ReportHeader}{Technical Report}

\draftnotesfalse

\begin{document}
\reporttitle
\begin{reportabstract}
\small\linespread{1.18}\selectfont
\textbf{Abstract}\par\vspace{3pt}
Existing video generation models remain constrained in maintaining long-horizon consistency, frequently forgetting previously observed scene structure and appearance across extended trajectories and viewpoints. Inspired by recent advances in coding agents, we introduce \emph{Code as Memory}, a training-free framework that represents persistent scene state via compact scene code as an \emph{Implicit World Memory}. The framework operates in two distinct stages: \emph{Online} generation incrementally constructs and updates the memory during exploration, while \emph{Offline} rendering holds the constructed memory fixed to synthesize high-quality videos along arbitrary target trajectories. Specifically, Online generation executes an iterative four-step pipeline: \textbf{(1)~Store} observed scene structure in compact code; \textbf{(2)~Read} and execute the code along a camera trajectory to render a structural proxy video; \textbf{(3)~Generate} realistic frames and previously unobserved content using a frozen pretrained video model conditioned on the proxy; and \textbf{(4)~Write} newly discovered scene structure back into the memory via a coding agent. Offline rendering then reuses the completed memory with the same proxy-rendering and frozen video synthesis steps without additional construction overhead. Across our 1,361-frame long-horizon revisit evaluation, \emph{Code as Memory} reduces primary native scene-representation size by \textbf{2--4 orders of magnitude} ($6.7\times 10^2$- to $1.6\times 10^4$-fold)---averaging \textbf{22.46~KiB (0.022~MiB)} of standalone scene code compared with 14.74--355.68~MiB for evaluated baselines---while achieving competitive long-horizon revisit self-consistency (19.52~dB PSNR, 0.536~SSIM) and strong visual quality (0.713~imaging quality, 0.512~aesthetic quality) without task-specific training, in a human-readable code representation.
\end{reportabstract}
\vspace{10pt plus 1fill}
\noindent\begin{minipage}{\linewidth}
\centering
\definecolor{figInk}{HTML}{1E2D40}
\definecolor{figBlueBd}{HTML}{B6CBE4}
\definecolor{figMintBg}{HTML}{EEF8F4}
\definecolor{figMintBd}{HTML}{9AD0BC}
\definecolor{figMintInk}{HTML}{2A755E}
\definecolor{figMintConn}{HTML}{4B7B6D}
\definecolor{dotRed}{HTML}{C95848}
\definecolor{dotAmber}{HTML}{E39B43}
\definecolor{dotGreen}{HTML}{49A072}
\resizebox{\linewidth}{!}{\begin{tikzpicture}[>=Stealth]
  \node[anchor=west, font=\footnotesize\bfseries, text=black!88] at (0.00, 4.68)
    {(a) World Memory Paradigms};

  \draw[black!78, line width=0.75pt] (0.00, 4.44) -- (9.55, 4.44);
  \node[anchor=west, font=\tiny\bfseries, text=camgray] at (0.18, 4.27) {PARADIGM};
  \node[anchor=west, font=\tiny\bfseries, text=camgray] at (2.86, 4.27) {STORED STATE};
  \node[anchor=west, font=\tiny\bfseries, text=camgray] at (7.36, 4.27) {SIZE \& PROPERTIES};
  \draw[black!16, line width=0.45pt] (0.00, 4.12) -- (9.55, 4.12);

  \fill[BurntOrange!80, rounded corners=0.7pt] (0.00, 3.48) rectangle (0.08, 4.02);
  \node[anchor=west, font=\scriptsize\bfseries, text=black!88] at (0.18, 3.88) {Temporal Context};
  \node[anchor=west, font=\tiny, text=camgray] at (0.18, 3.60) {Streaming / Caches};
  \node[anchor=west, font=\tiny, text=black!84] at (2.86, 3.88)
    {\textbf{Temporal states} \& history};
  \node[anchor=west, font=\tiny, text=camgray] at (2.86, 3.60) {Chunk / cache propagation};
  \node[anchor=west, font=\tiny\bfseries, text=BurntOrange!85!black] at (7.36, 3.88) {Grows with $T$};
  \node[anchor=west, fill=BurntOrange!12, rounded corners=1.8pt, inner sep=1.6pt, font=\tiny, text=BurntOrange!85!black]
    at (7.36, 3.59) {Context-bound};
  \draw[black!12, line width=0.4pt] (0.00, 3.38) -- (9.55, 3.38);

  \fill[BrickRed!74, rounded corners=0.7pt] (0.00, 2.74) rectangle (0.08, 3.28);
  \node[anchor=west, font=\scriptsize\bfseries, text=black!88] at (0.18, 3.14) {Geometry-Supported};
  \node[anchor=west, font=\tiny, text=camgray] at (0.18, 2.86) {Point Maps / 3DGS};
  \node[anchor=west, font=\tiny\bfseries, text=black!84] at (2.86, 3.14) {Dense 3D primitives};
  \node[anchor=west, font=\tiny, text=camgray] at (2.86, 2.86) {Multi-view fusion};
  \node[anchor=west, font=\tiny\bfseries, text=BrickRed!80!black] at (7.36, 3.14) {Scales with scene};
  \node[anchor=west, fill=BrickRed!11, rounded corners=1.8pt, inner sep=1.6pt, font=\tiny, text=BrickRed!82!black]
    at (7.36, 2.85) {Heavy geometry};
  \draw[black!12, line width=0.4pt] (0.00, 2.64) -- (9.55, 2.64);

  \fill[Violet!74, rounded corners=0.7pt] (0.00, 2.00) rectangle (0.08, 2.54);
  \node[anchor=west, font=\scriptsize\bfseries, text=black!88] at (0.18, 2.40) {Retrieval / Implicit};
  \node[anchor=west, font=\tiny, text=camgray] at (0.18, 2.12) {Views / Learned Tokens};
  \node[anchor=west, font=\tiny, text=black!84] at (2.86, 2.40)
    {\textbf{History bank} \& latents};
  \node[anchor=west, font=\tiny, text=camgray] at (2.86, 2.12) {Pose-indexed / learned};
  \node[anchor=west, font=\tiny\bfseries, text=Violet!80!black] at (7.36, 2.40) {High latent cost};
  \node[anchor=west, fill=black!7, rounded corners=1.8pt, inner sep=1.6pt, font=\tiny, text=black!65]
    at (7.36, 2.11) {Opaque / trained};

  \draw[fill=campale!45, draw=camblue!82, rounded corners=3.6pt, line width=0.85pt]
    (0.00, 0.36) rectangle (9.55, 1.80);
  \fill[camblue, rounded corners=1.2pt] (0.00, 0.38) rectangle (0.10, 1.78);

  \node[anchor=west, font=\scriptsize\bfseries, text=camblue!95!black] at (0.20, 1.48)
    {Code as Memory};
  \node[anchor=west, fill=camblue, rounded corners=1.6pt, inner xsep=2.8pt, inner ysep=1.1pt,
        font=\tiny\bfseries, text=white] at (0.20, 1.10) {OURS};
  \node[anchor=west, font=\tiny, text=camblue!82!black] at (0.96, 1.10) {Training-free};
  \node[anchor=west, font=\tiny\bfseries, text=figInk] at (0.20, 0.72)
    {Implicit World Memory};

  \begin{scope}
    \clip[rounded corners=2.4pt] (2.86, 0.64) rectangle (4.24, 1.70);
    \fill[white] (2.86, 0.64) rectangle (4.24, 1.70);
    \fill[camblue!13] (2.86, 1.48) rectangle (4.24, 1.70);
    \draw[camblue!26, line width=0.35pt] (2.86, 1.48) -- (4.24, 1.48);
  \end{scope}
  \draw[camblue!72, rounded corners=2.4pt, line width=0.58pt]
    (2.86, 0.64) rectangle (4.24, 1.70);
  \fill[dotRed]   (2.99, 1.59) circle (0.032);
  \fill[dotAmber] (3.09, 1.59) circle (0.032);
  \fill[dotGreen] (3.19, 1.59) circle (0.032);
  \node[anchor=center, scale=0.84, font=\ttfamily\tiny, text=camblue!92!black]
    at (3.76, 1.59) {scene.py};
  \node[anchor=west, scale=0.88, font=\ttfamily\tiny, text=black!86] at (2.98, 1.35)
    {\textcolor{camblue}{s}=Scene()};
  \node[anchor=west, scale=0.88, font=\ttfamily\tiny, text=black!86] at (2.98, 1.16)
    {\textcolor{figMintInk}{add}(Obj)};
  \node[anchor=west, scale=0.88, font=\ttfamily\tiny, text=black!86] at (2.98, 0.97)
    {\textcolor{BurntOrange!85!black}{update}(v)};
  \node[anchor=west, scale=0.88, font=\ttfamily\tiny, text=black!86] at (2.98, 0.78)
    {\textcolor{Violet!80!black}{render}(c)};
  \node[anchor=center, font=\tiny\bfseries, text=camblue!92!black]
    at (3.55, 0.49) {Scene Code};

  \draw[{Stealth[length=2.2pt,width=1.7pt]}-{Stealth[length=2.2pt,width=1.7pt]}, figMintConn, line width=0.50pt]
    (4.29, 1.43) -- (4.63, 1.43);
  \draw[fill=figMintBg, draw=figMintBd, rounded corners=2.4pt, line width=0.55pt]
    (4.68, 1.16) rectangle (7.16, 1.70);
  \node[anchor=west, font=\tiny\bfseries, text=figInk] at (4.79, 1.53) {Online};
  \node[anchor=west, scale=0.85, font=\tiny, text=camgray] at (4.79, 1.31)
    {Store\,$\to$\,Read\,$\to$\,Gen\,$\to$\,Write};

  \draw[-{Stealth[length=2.2pt,width=1.7pt]}, camblue!85, line width=0.50pt]
    (4.29, 0.77) -- (4.63, 0.77);
  \draw[fill=white, draw=figBlueBd, rounded corners=2.4pt, line width=0.55pt]
    (4.68, 0.50) rectangle (7.16, 1.04);
  \node[anchor=west, font=\tiny\bfseries, text=figInk] at (4.79, 0.87) {Offline};
  \node[anchor=west, scale=0.85, font=\tiny, text=camgray] at (4.79, 0.65)
    {Proxy\,$\to$\,Frozen Video};

  \node[anchor=west, font=\tiny\bfseries, text=camblue] at (7.36, 1.48)
    {KiB-scale code};
  \node[anchor=west, font=\tiny\bfseries, text=figInk!88] at (7.36, 1.10)
    {Reusable state};
  \node[anchor=west, fill=camblue, rounded corners=1.8pt, inner xsep=3.0pt, inner ysep=1.4pt,
        font=\tiny\bfseries, text=white] at (7.36, 0.72) {Inspectable code};

  \node[anchor=west, font=\footnotesize\bfseries, text=black!88] at (9.98, 4.68)
    {(b) Primary Scene Size (Log Scale, 1,361f)};

  \draw[black!78, line width=0.75pt] (9.98, 4.44) -- (16.00, 4.44);
  \draw[black!78, line width=0.75pt] (9.98, 0.36) -- (16.00, 0.36);

  \node[anchor=west, font=\tiny\bfseries, text=camgray] at (10.04, 4.27) {METHOD};
  \fill[BurntOrange!78] (11.38, 4.22) rectangle (11.48, 4.32);
  \node[anchor=west, scale=0.80, font=\tiny, text=camgray] at (11.51, 4.27) {Temporal};
  \fill[BrickRed!72] (12.66, 4.22) rectangle (12.76, 4.32);
  \node[anchor=west, scale=0.80, font=\tiny, text=camgray] at (12.79, 4.27) {Geometry};
  \fill[Violet!70] (13.98, 4.22) rectangle (14.08, 4.32);
  \node[anchor=west, scale=0.80, font=\tiny, text=camgray] at (14.11, 4.27) {Implicit};
  \fill[camblue] (15.16, 4.22) rectangle (15.26, 4.32);
  \node[anchor=west, scale=0.80, font=\tiny\bfseries, text=camblue] at (15.29, 4.27) {Ours};
  \draw[black!16, line width=0.45pt] (9.98, 4.12) -- (16.00, 4.12);

  \fill[campale!65, rounded corners=1.6pt] (9.98, 1.44) rectangle (16.00, 1.98);

  \foreach \gx in {11.80, 12.52, 13.24, 13.96, 14.68, 15.40} {
    \draw[black!12, densely dashed, line width=0.35pt] (\gx, 1.38) -- (\gx, 4.10);
  }
  \draw[black!42, line width=0.45pt] (11.80, 1.38) -- (11.80, 4.10);
  \draw[black!42, line width=0.45pt] (11.80, 1.38) -- (15.55, 1.38);

  \node[anchor=north, scale=0.84, font=\tiny, text=camgray] at (11.80, 1.36) {$10^{-2}$};
  \node[anchor=north, scale=0.84, font=\tiny, text=camgray] at (12.52, 1.36) {$10^{-1}$};
  \node[anchor=north, scale=0.84, font=\tiny, text=camgray] at (13.24, 1.36) {$10^{0}$};
  \node[anchor=north, scale=0.84, font=\tiny, text=camgray] at (13.96, 1.36) {$10^{1}$};
  \node[anchor=north, scale=0.84, font=\tiny, text=camgray] at (14.68, 1.36) {$10^{2}$};
  \node[anchor=north, scale=0.84, font=\tiny, text=camgray] at (15.40, 1.36) {$10^{3}$};
  \node[anchor=north, scale=0.82, font=\tiny, text=camgray] at (15.80, 1.36) {MiB};

  \node[anchor=east, scale=0.88, font=\tiny, text=black!84] at (11.73, 3.92) {Spatia};
  \fill[BrickRed!68, rounded corners=0.8pt] (11.80, 3.83) rectangle (15.08, 4.01);
  \node[anchor=west, scale=0.82, font=\tiny, text=black!72] at (15.11, 3.92) {355.7};

  \node[anchor=east, scale=0.88, font=\tiny, text=black!84] at (11.73, 3.58) {GIM-World};
  \fill[Violet!66, rounded corners=0.8pt] (11.80, 3.49) rectangle (14.78, 3.67);
  \node[anchor=west, scale=0.82, font=\tiny, text=black!72] at (14.81, 3.58) {137.5};

  \node[anchor=east, scale=0.88, font=\tiny, text=black!84] at (11.73, 3.24) {Matrix-Game 3.0};
  \fill[BurntOrange!74, rounded corners=0.8pt] (11.80, 3.15) rectangle (14.71, 3.33);
  \node[anchor=west, scale=0.82, font=\tiny, text=black!72] at (14.74, 3.24) {111.3};

  \node[anchor=east, scale=0.88, font=\tiny, text=black!84] at (11.73, 2.90) {WorldCrafter};
  \fill[Violet!66, rounded corners=0.8pt] (11.80, 2.81) rectangle (14.64, 2.99);
  \node[anchor=west, scale=0.82, font=\tiny, text=black!72] at (14.67, 2.90) {88.6};

  \node[anchor=east, scale=0.88, font=\tiny, text=black!84] at (11.73, 2.56) {GEN3C};
  \fill[BrickRed!68, rounded corners=0.8pt] (11.80, 2.47) rectangle (14.42, 2.65);
  \node[anchor=west, scale=0.82, font=\tiny, text=black!72] at (14.45, 2.56) {43.0};

  \node[anchor=east, scale=0.88, font=\tiny, text=black!84] at (11.73, 2.22) {L3G-World};
  \fill[BrickRed!68, rounded corners=0.8pt] (11.80, 2.13) rectangle (14.08, 2.31);
  \node[anchor=west, scale=0.82, font=\tiny, text=black!72] at (14.11, 2.22) {14.7};

  \node[anchor=east, scale=0.88, font=\tiny\bfseries, text=camblue!95!black] at (11.73, 1.80)
    {Code as Memory};
  \fill[camblue, rounded corners=0.8pt] (11.80, 1.71) rectangle (12.05, 1.89);
  \node[anchor=west, scale=0.84, font=\tiny\bfseries, text=camblue!95!black] at (12.09, 1.80)
    {0.022 MiB \textnormal{(22.46 KiB)}};

  \draw[camblue!55, densely dotted, line width=0.45pt] (14.08, 2.13) -- (14.08, 1.50);
  \draw[camblue!65, line width=0.45pt] (15.08, 1.49) -- (15.08, 1.61);
  \draw[{Stealth[length=2.3pt,width=1.8pt]}-{Stealth[length=2.3pt,width=1.8pt]}, camblue, line width=0.65pt]
    (12.05, 1.55) -- (14.08, 1.55);
  \draw[-{Stealth[length=2.3pt,width=1.8pt]}, camblue!75, densely dashed, line width=0.55pt]
    (14.08, 1.55) -- (15.08, 1.55);
  \node[anchor=center, fill=campale!92, inner xsep=2.2pt, inner ysep=0.6pt, rounded corners=1.2pt,
        scale=0.82, font=\tiny\bfseries, text=camblue!95!black] at (13.62, 1.55)
    {2--4 orders smaller ($10^2$--$10^4\times$)};

  \draw[black!18, line width=0.45pt] (9.98, 0.95) -- (16.00, 0.95);
  \node[anchor=west, scale=0.88, font=\tiny, text=figInk] at (10.04, 0.76)
    {\textbf{1,361f Results (Ours):} \textbf{0.536} SSIM \,$\cdot$\, \textbf{19.52 dB} PSNR \,$\cdot$\, \textbf{0.218} LPIPS};
  \node[anchor=west, scale=0.88, font=\tiny, text=figInk] at (10.04, 0.52)
    {\textbf{0.713} Imaging Quality \,$\cdot$\, \textbf{0.512} Aesthetic Quality};
\end{tikzpicture}}

\vspace{6pt}
\captionsetup{hypcap=false,font=small,skip=6pt}

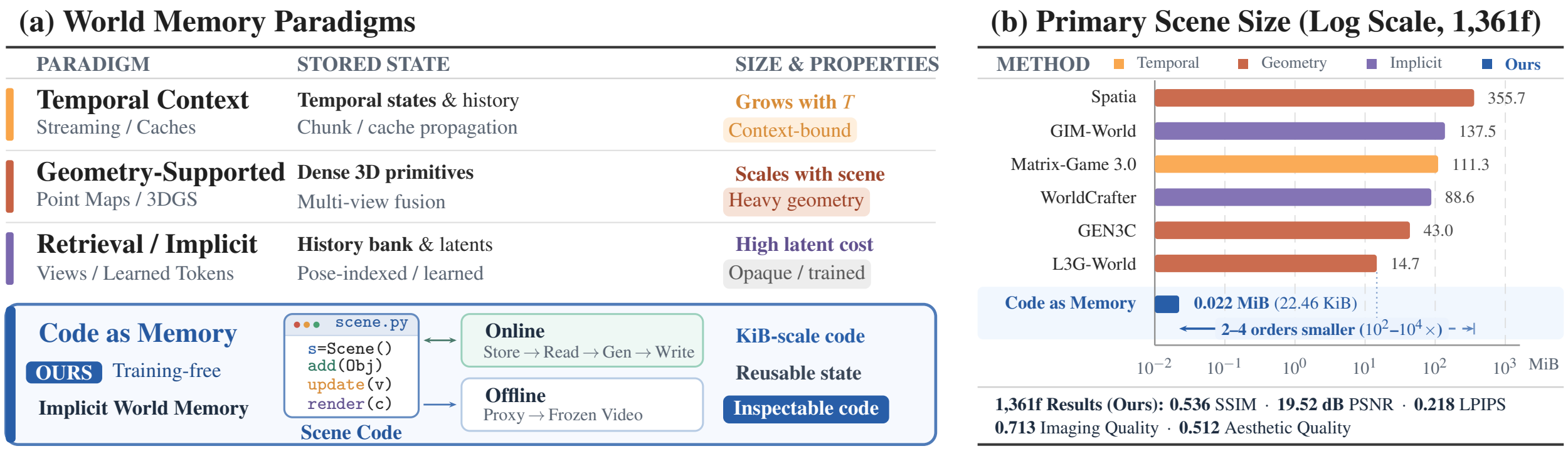
\captionof{figure}{\textbf{Overview of \emph{Code as Memory} and 1,361-frame results.} \textbf{(a)}~World memory paradigms: \emph{Code as Memory} stores compact scene code (\texttt{scene.py}) updated \emph{Online} and reused \emph{Offline} with a frozen video backbone. \textbf{(b)}~Primary native scene-representation size (log scale, Table~\ref{tab:main}): 22.46~KiB vs.\ 14.74--355.68~MiB (2--4 orders smaller), with competitive revisit consistency and quality.}
\label{fig:teaser}
\end{minipage}

\clearpage
\reporttoc
\clearpage
\section{Introduction}
\label{sec:introduction}

Recent video generation models and video world models can synthesize visually compelling environments with realistic appearance and coherent short-range motion~\citep{liang2026cvm,yu2026worldcrafter}. Yet long-horizon video generation remains fundamentally bottlenecked by memory persistence. As a camera explores an environment over extended trajectories and later returns to previously visited regions, objects, geometry, and spatial layouts must remain consistent even long after earlier observations leave the generator's immediate context window. Sustaining such long-term consistency requires a persistent world memory that stays compact, informative, and reliably queryable across long rollouts spanning over a thousand frames.

Existing persistent memory mechanisms for long-term video generation span three broad families, summarized in Figure~\ref{fig:teaser}(a) and detailed in Section~\ref{sec:related-work}. \emph{Temporal context and streaming methods} extend rollouts by propagating cached temporal states or retrieving chunk-level context~\citep{henschel2025streamingt2v,wang2026matrixgame3}. \emph{Geometry-supported memory} maintains explicit 3D representations such as point clouds, depth-derived caches, or 3D Gaussian primitives~\citep{kerbl2023gaussian,ren2025gen3c,zhao2025spatia,choi2026l3gworld} for multi-view querying. \emph{Retrieval and learned implicit memory} stores historical visual observations or compresses them into pose-conditioned latent memory tokens~\citep{xiao2025worldmem,yu2026worldcrafter,wei2026gimworld}. Although these mechanisms can coexist and some geometric memories scale with scene extent rather than stream length, existing approaches still navigate difficult trade-offs among primary representation storage (typically tens to hundreds of MiB per scene), task-specific memory training, and long-horizon structural reliability in complex real-world scenes.

Inspired by recent advances in coding agents, we introduce \emph{Code as Memory}, a training-free framework that represents persistent scene state through compact scene code as an \emph{Implicit World Memory}. Our core insight is to decouple long-term structural memory from photorealistic appearance synthesis: succinct scene code retains reusable spatial layout and object geometry, while a frozen pretrained video generator supplies realistic textures and synthesizes previously unobserved regions. Whereas prior works have demonstrated executable code for 3D scene authoring, rule-consistent simulation, and proxy-conditioned video synthesis~\citep{hu2024scenecraft,chen2026codeworld,huang2026programmable,liang2026cvm}, we formulate incrementally updated Blender Python code as a training-free persistent world memory tailored to long-horizon visual revisitation, achieving an effective balance between generation quality and primary scene-representation storage.

The framework operates in two complementary stages---\emph{Online} generation and \emph{Offline} rendering---as illustrated in Figure~\ref{fig:pipelines}. In the \emph{Online} stage, a coding agent initializes the memory from an input observation and iterates a four-step \textsc{Store--Read--Generate--Write} pipeline: (1)~store observed scene structure in code; (2)~read and execute the code along a camera trajectory to render a structural proxy video~\citep{liang2026cvm}; (3)~generate photorealistic frames and unseen content using a frozen pretrained video model conditioned on the proxy; and (4)~write newly discovered structure from the generated observations back into the memory. In the \emph{Offline} stage, the constructed memory is held fixed and reused with the same proxy-rendering and video-synthesis pipeline along arbitrary target trajectories. Both stages rely purely on pretrained components without task-specific training.

Overall, \emph{Code as Memory} delivers substantial gains in representation compactness and long-horizon usability without additional training. Across our 1,361-frame long-horizon revisit evaluation (Section~\ref{sec:experiments}), its primary native scene representation averages \textbf{22.46~KiB (0.022~MiB)} of standalone scene code per scene---\textbf{2--4 orders of magnitude smaller} ($6.7\times 10^2$- to $1.6\times 10^4$-fold) than the 14.74--355.68~MiB primary representations of evaluated baselines (Section~\ref{sec:storage}, Figure~\ref{fig:teaser}(b)). At the same time, it achieves competitive revisit self-consistency (19.52~dB PSNR, 0.536~SSIM, 0.218~LPIPS) and the highest imaging quality (0.713) and aesthetic quality (0.512) among evaluated methods, while keeping scene structure human-readable and inspectable.

\section{Related Work}
\label{sec:related-work}

Long-horizon video generation preserves information through temporal features, geometric maps, historical views, learned tokens, or executable programs. These mechanisms can coexist within one system.

\paragraph{Temporal context and streaming generation.}
Autoregressive and streaming paradigms extend video rollouts by propagating temporal context across chunks. Diffusion Forcing trains sequence diffusion models with independent per-token noise levels to support variable-length causal rollouts~\citep{chen2024diffusionforcingnexttokenprediction}, while StreamingT2V combines attention to the preceding chunk with appearance features from the initial chunk to preserve continuity~\citep{henschel2025streamingt2v}. Recent interactive world models further couple streaming generation with long-range conditioning or post-training alignment: Matrix-Game~3.0 integrates camera-aware memory retrieval and injection~\citep{wang2026matrixgame3}; WorldPlay dynamically rebuilds past context with temporal reframing and context-forcing distillation for real-time consistency~\citep{sun2026worldplaylongtermgeometricconsistency}; and CohereWorld reinforces spatial and closed-loop revisit consistency via post-training rewards~\citep{xiao2026cohereworldreinforcingspatiallonghorizon}. Such systems extend temporal coherence, but temporal context alone differs from an explicitly addressable scene representation. \emph{Code as Memory} retains structural state in a reusable program queried through rendering, independently of when a region was last visible.

\paragraph{Geometry-supported world memory.}
A widely adopted approach grounds multi-view generation in explicit 3D scene geometry. ViewCrafter conditions video diffusion on coarse 3D point-cloud clues for novel-view synthesis~\citep{yu2024viewcraftertamingvideodiffusion}, and WonderWorld interactively constructs explicit 3D scenes from a single image via fast geometric expansion~\citep{yu2025wonderworldinteractive3dscene}. For long-horizon camera trajectories, GEN3C renders depth-derived point caches to guide generation~\citep{ren2025gen3c}, Spatia maintains an updatable point cloud through visual SLAM with 3D-aware interactive editing~\citep{zhao2025spatia}, and PersistentMem maintains a continual, geometrically aligned RGB-D 3D memory across extended rollouts~\citep{yu2026persistentmemcontinual3dmemory}. L3G-World stores VAE features in a latent 3D Gaussian memory, adding primitives in newly observed regions and refining existing ones~\citep{choi2026l3gworld}, showing that geometric memory scales with scene extent rather than stream length. These approaches provide spatially queryable evidence through reconstructed primitives. \emph{Code as Memory} shares their use of geometry for guidance, but stores a compact procedural description of coarse scene structure and delegates detailed appearance to a frozen video generator.

\paragraph{Retrieval and learned implicit memory.}
Another family retrieves historical visual observations or compresses them into learned memory tokens. WorldMem stores frames with associated states and uses memory attention to recover relevant observations~\citep{xiao2025worldmem}; Context-as-Memory retrieves views using camera field-of-view overlap, while VMem uses surfels to index previously observed views~\citep{yu2025contextasmemory,li2025vmem}. COMET integrates spatial structure across historical observations into compositional memories and injects predicted target-view memories via memory attention~\citep{gao2026cometcompositionalmemorytemporally}. Learned implicit architectures further compress the conditioning interface: WorldCrafter jointly learns a memory encoder and pose-conditioned readout producing a fixed set of target-view tokens~\citep{yu2026worldcrafter}, and GIM-World learns geometry-aware memory tokens while pruning historical inputs to bound encoding cost~\citep{wei2026gimworld}. Thus, generator token count, retained history, and total persistent storage are separate quantities whose scaling depends on the implementation. Relative to these learned feature interfaces, \emph{Code as Memory} exposes scene structure as inspectable, executable code queried by rendering without training a task-specific memory encoder.

\paragraph{Programmatic scenes and code-conditioned video.}
Using language and coding agents to author procedural 3D scenes has progressed rapidly: 3D-GPT employs LLMs for instruction-driven procedural 3D modeling~\citep{sun20243dgptprocedural3dmodeling}, SceneCraft uses LLM agents to synthesize and iteratively refine Blender code for 3D scene authoring and video guidance~\citep{hu2024scenecraft}, and BlenderGym benchmarks vision-language agents on iterative 3D graphics editing in Blender~\citep{gu2025blendergymbenchmarkingfoundationalmodel}. Building on executable scene state for world simulation, Code World Model maintains persistent state and rule-consistent evolution coupled to video generation through visual proxies~\citep{chen2026codeworld}, Programmable World Model separates executable state transitions from generative rendering to preserve off-screen entities and non-visual attributes~\citep{huang2026programmable}, and Code Video Model conditions a pretrained video generator on executable scene previews via training-free early-step guidance~\citep{liang2026cvm}. Closely related concurrent efforts augment code-conditioned rendering with dedicated visual appearance caches to improve revisit fidelity: Eidetic Code World Model (Paintress) pairs an executable geometric proxy with a 3D Gaussian appearance memory in a shared coordinate frame~\citep{tian2026eideticcodeworldmodel}, and MemoRenderer combines engine-rendered structural maps with geometry-aligned coordinate maps to retrieve historical visual patches~\citep{lin2026memorenderercodedrivengenerativeworld}.

\emph{Code as Memory} focuses on formulating a standalone scene program (\texttt{scene.py}) itself as a compact \emph{Implicit World Memory} for long-horizon visual revisitation, without auxiliary dense visual caches or task-specific memory training. Its Online \textsc{Store--Read--Generate--Write} loop incorporates structure inferred from generated observations into \texttt{scene.py}, and Offline rendering reuses the finalized program across trajectories with a frozen video backbone. Repeated visits need not append duplicate observations, while newly observed structure expands the program only as scene coverage grows.

\section{Code as Memory}
\label{sec:memory}
\begin{figure}[tbp]
\centering
\includegraphics[width=0.97\linewidth]{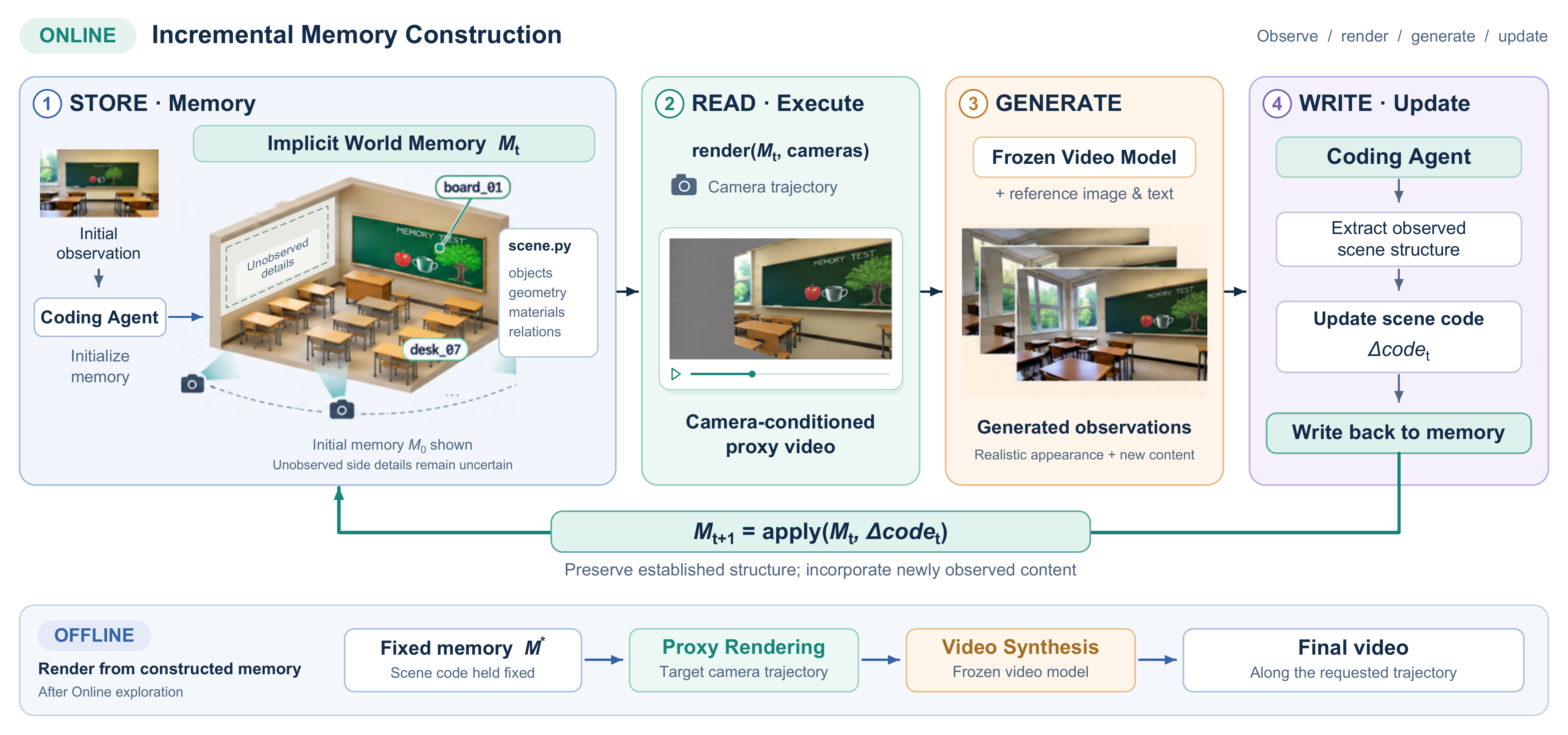}
\caption{\textbf{Pipeline overview of \emph{Code as Memory}.} \textbf{Online:} iterates \textsc{Store} ($M_t$), \textsc{Read} (Blender proxy), \textsc{Generate} (frozen video model), and \textsc{Write} ($M_{t+1}=\mathrm{apply}(M_t,\Delta\mathrm{code}_t)$) to incrementally build scene code. \textbf{Offline:} holds $M^*$ fixed for multi-trajectory rendering.}
\label{fig:pipelines}
\end{figure}

\emph{Code as Memory} represents persistent scene state as compact, executable Blender Python code---an \emph{Implicit World Memory}---rather than dense 3D geometric caches, multi-megabyte frame or latent retrieval banks, or window-limited temporal caches. Our core design principle decouples \emph{long-term structural persistence} from \emph{photorealistic appearance synthesis}: concise scene code preserves 3D layout, objects, and spatial relations across arbitrary horizons, while a frozen pretrained video generator supplies realistic textures and unseen content. Unlike static proxy-conditioning pipelines or code-driven authoring and simulation workflows that do not update scene code from generated video observations, Code as Memory couples executable scene code and a frozen video generator in a \emph{closed loop}: scene code anchors long-interval 3D geometry via proxy rendering, while newly synthesized visual content in unmodeled regions is written back into \texttt{scene.py} by a coding agent. As illustrated in Figure~\ref{fig:pipelines}, we first formulate the Implicit World Memory representation (Section~\ref{sec:memory-rep}), then detail proxy-conditioned synthesis and observation-driven code updates (Section~\ref{sec:memory-ops}), and finally compose them into our Online and Offline workflows (Section~\ref{sec:pipelines}).

\subsection{Implicit World Memory Representation}
\label{sec:memory-rep}
Let $t \in \{0,1,\ldots\}$ index generation and update steps. The \textsc{Store} operation maintains the persistent scene state as a single, self-contained, executable Blender Python script $M_t$ (\texttt{scene.py}), which procedurally encodes observed objects, geometry, materials, lighting, and spatial relations. The scene representation requires no external 3D asset libraries, auxiliary state files, or explicit visibility masks. Unobserved or occluded regions remain unmodeled in $M_t$ and appear as neutral-gray unknown regions in the rendered proxy video.

Rather than targeting photorealistic reconstruction, $M_t$ serves as an observation-updated structural memory for long-horizon visual revisitation. It preserves reusable structural anchors---object identities, coarse geometry and materials, and 3D coordinates---while a frozen pretrained video generator supplies fine textures and realistic illumination. This separation allows the scene code to retain persistent 3D structure without explicitly modeling every visual detail.

Because static geometry is represented symbolically in reusable code, revisiting an already-modeled region does not duplicate its representation in $M_t$. The memory expands only as unmodeled scene content is incorporated, not merely as more frames are generated, so its footprint scales with distinct scene content rather than video length $T$ (Section~\ref{sec:storage} reports this primary representation size, excluding reference images and generation state).
\subsection{Proxy-Conditioned Synthesis and Code Updates}
\label{sec:memory-ops}
\paragraph{\textsc{Read} and \textsc{Generate}: proxy rendering and frozen video synthesis.}
Given a camera trajectory $C_t = \{c_{t,1}, \dots, c_{t,n_t}\}$, querying the Implicit World Memory executes two training-free operations:
\begin{equation}
\begin{aligned}
&V_t^{\mathrm{proxy}} = \mathrm{render}(M_t, C_t), \\[2pt]
&\hat{V}_t = G_\theta(V_t^{\mathrm{proxy}}, I_{\mathrm{ref}}, p).
\end{aligned}
\label{eq:query}
\end{equation}
In \textsc{Read}, headless Blender executes $M_t$ along poses $C_t$ to render a deterministic, multi-view-consistent proxy video $V_t^{\mathrm{proxy}}$: modeled geometry anchors long-interval revisits regardless of context-window limits, while unmodeled space appears as neutral gray unknown regions. In \textsc{Generate}, a frozen pretrained video model $G_\theta$ takes only three inputs---the proxy video $V_t^{\mathrm{proxy}}$ (with its gray unknown regions), appearance reference image(s) $I_{\mathrm{ref}}$ (initialized from the initial frame $I_0$), and text prompt $p$---and synthesizes photorealistic frames $\hat{V}_t$ without training or extra mask inputs. Following proxy-conditioned video generation~\citep{liang2026cvm}, $G_\theta$ conditions on this visual proxy rather than raw code, preserving modeled structure while filling gray unknown regions with coherent new content.

\paragraph{\textsc{Write}: observation-driven code updates.}
From an initial observation $(I_0, p)$, a coding agent creates the initial script $M_0$ from visible scene structure while leaving occluded or out-of-view regions unmodeled. During exploration, whenever generated observations $\hat{V}_t$ populate gray unknown regions with newly visible objects or scene boundaries, the coding agent inspects $\hat{V}_t$ alongside the current script $M_t$ and camera poses $C_t$ to propose a code update $\Delta\mathrm{code}_t$ and produce the next executable Blender Python script:
\begin{equation}
\begin{aligned}
&\Delta\mathrm{code}_t = \mathrm{update}(M_t, \hat{V}_t, C_t), \\[2pt]
&M_{t+1} = \mathrm{apply}(M_t, \Delta\mathrm{code}_t).
\end{aligned}
\label{eq:update}
\end{equation}
Here $\Delta\mathrm{code}_t$ denotes the coding agent's scene-code revision (whether emitted as a targeted edit or a rewritten script) and $\mathrm{apply}$ commits it to produce a complete, updated \texttt{scene.py} ready to render the next proxy video, preserving established object anchors while integrating newly observed structure and verifying headless Blender executability prior to commitment. Because $M_t$ is human-readable Blender Python code, the stored structural state remains directly inspectable and can be adjusted in \texttt{scene.py} when desired.

\subsection{Online Generation and Offline Rendering}
\label{sec:pipelines}
The four primitives above compose into two complementary training-free stages---\textbf{Online} generation and \textbf{Offline} rendering (Figure~\ref{fig:pipelines})---sharing the identical Blender Python memory, headless Blender renderer, and frozen video generator while differing in memory mutability and compute budget.

\paragraph{Online generation (incremental memory construction).}
Online generation builds the Implicit World Memory incrementally while emitting video chunks along an exploration path $\{C_0, \dots, C_{K-1}\}$. Starting from $M_0 = \mathrm{init}(I_0, p)$, each iteration $t \in \{0, \dots, K-1\}$ executes \textsc{Read} and \textsc{Generate} (Equation~\ref{eq:query}) on $M_t$, then invokes the coding agent to update \texttt{scene.py} with newly revealed structure via \textsc{Write} (Equation~\ref{eq:update}), returning both the chunk sequence $\{\hat{V}_t\}_{t=0}^{K-1}$ and the completed memory $M^* = M_K$. When entering an unmodeled region under partial coverage, $G_\theta$ synthesizes plausible unseen structure that \textsc{Write} subsequently locks into $M_{t+1}$ so future revisits receive concrete Blender proxy guidance, while keeping the evolving scene code human-readable and inspectable. We note that \emph{Online} denotes incremental chunk-by-chunk availability rather than real-time throughput, since each step incurs agent revision, headless Blender rendering, and video synthesis latency (Section~\ref{sec:limitations}).

\paragraph{Offline rendering (reusable synthesis from fixed $M^*$).}
Once Online construction produces $M^*$, Offline rendering holds $M^*$ fixed and synthesizes video along any target camera trajectory $C_{\mathrm{target}}$ using only \textsc{Read} and \textsc{Generate} (Equation~\ref{eq:query}, with $M_t = M^*$ and $C_t = C_{\mathrm{target}}$), without coding-agent calls or \textsc{Write}. Decoupling rendering from construction provides three practical advantages: (i) \emph{write-once, render-many reuse} across arbitrary unseen camera paths and extended revisit trajectories at zero additional construction cost; (ii) \emph{complete structural coverage}, avoiding the partial-coverage gaps of initial exploration; and (iii) \emph{inspectable scene structure} in $M^*$ (\texttt{scene.py}) that can be adjusted prior to re-rendering if needed.

\paragraph{Operating budgets, implementation, and evaluation scope.}
Online generation constructs $M_t$ causally along the exploration trajectory under per-step agent, Blender rendering, and video synthesis cost, whereas Offline rendering amortizes construction into reusable, rendering-only synthesis from fixed $M^*$. In our implementation, we instantiate the coding agent with GPT-6 Astra, the scene representation and proxy renderer with headless Blender Python, and the frozen pretrained video generator $G_\theta$ with SolarRenderer (a pretrained proxy-conditioned video generation backbone). Following this two-stage workflow, our 1,361-frame evaluation in Section~\ref{sec:experiments} first builds each scene's memory $M^*$ via the Online loop and then renders the full trajectory Offline with SolarRenderer; Section~\ref{sec:storage} analyzes primary storage for $M^*$, and Section~\ref{sec:limitations} discusses practical limitations and computational trade-offs.

\section{Experiments}
\label{sec:experiments}
We evaluate preservation of previously observed scene appearance, visual quality, and primary scene-representation size over a fixed 1,361-frame rollout across diverse static scenes.

\subsection{Experimental Setup}
\label{sec:setup}
\paragraph{Evaluation protocol.}
We evaluate all methods on a curated benchmark of diverse static scenes using shared initial images, text prompts, and camera trajectories, together with each method's standard input adapter. Each trajectory spans 1,361 frames (excluding model-specific terminal padding) and contains 36 matched first-visit/revisit frame pairs for measuring long-horizon visual revisitation. Scores are averaged across pairs within each scene and then weighted equally across scenes. For Code as Memory, each scene's Blender Python script $M^*$ is first constructed iteratively via the Online loop---GPT-6 Astra initializes $M_0$ from the first frame and updates the script across 340-frame trajectory chunks from selected generated keyframes---and the finalized $M^*$ then renders the full 1,361-frame proxy video in headless Blender for Offline synthesis with the frozen SolarRenderer backbone.

\begin{table}[t]
\centering
\caption{\textbf{Quantitative comparison on 1,361-frame long-horizon revisit rollouts.} Metrics are averaged within each scene and equally across scenes; \textbf{bold} marks the best column value (Sections~\ref{sec:setup}--\ref{sec:storage}).}
\label{tab:main}
\small
\setlength{\tabcolsep}{7pt}
\newcommand{\camMainHead}[1]{\multicolumn{1}{c}{\begin{tabular}[c]{@{}c@{}}#1\end{tabular}}}
\begin{tabular}{lccccccc}
\toprule
& \multicolumn{2}{c}{Scene Representation} & \multicolumn{3}{c}{Revisit Self-Consistency} & \multicolumn{2}{c}{Generation Quality}\\
\cmidrule(lr){2-3}\cmidrule(lr){4-6}\cmidrule(lr){7-8}
Method & \camMainHead{Size (MiB)$\downarrow$} & \camMainHead{Rel. ($\times$)$\downarrow$} & \camMainHead{PSNR$\uparrow$} & \camMainHead{SSIM$\uparrow$} & \camMainHead{LPIPS$\downarrow$} & \camMainHead{Imaging\\Quality$\uparrow$} & \camMainHead{Aesthetic\\Quality$\uparrow$}\\
\midrule
\multicolumn{8}{l}{\textit{Temporal Context}}\\
Matrix-Game 3.0 & 111.27 & $5.1{\times}10^3$ & 17.02 & 0.474 & 0.303 & 0.552 & 0.412\\
\midrule
\multicolumn{8}{l}{\textit{Geometry-Supported Memory}}\\
GEN3C & 42.97 & $2.0{\times}10^3$ & 18.14 & 0.530 & 0.272 & 0.578 & 0.463\\
Spatia & 355.68 & $1.6{\times}10^4$ & 17.62 & 0.513 & 0.207 & 0.606 & 0.506\\
L3G-World & 14.74 & $6.7{\times}10^2$ & 17.31 & 0.425 & 0.280 & 0.561 & 0.486\\
\midrule
\multicolumn{8}{l}{\textit{Learned Implicit Memory}}\\
WorldCrafter & 88.62 & $4.0{\times}10^3$ & \textbf{20.13} & 0.516 & \textbf{0.187} & 0.673 & 0.475\\
GIM-World & 137.51 & $6.3{\times}10^3$ & 17.45 & 0.481 & 0.264 & 0.583 & 0.442\\
\midrule
\multicolumn{8}{l}{\textit{Implicit World Memory (Ours)}}\\
\textbf{Code as Memory} & \textbf{0.022} & \textbf{1} & 19.52 & \textbf{0.536} & 0.218 & \textbf{0.713} & \textbf{0.512}\\
\bottomrule
\end{tabular}
\end{table}

\begin{figure}[!t]
  \centering
  \includegraphics[width=\linewidth]{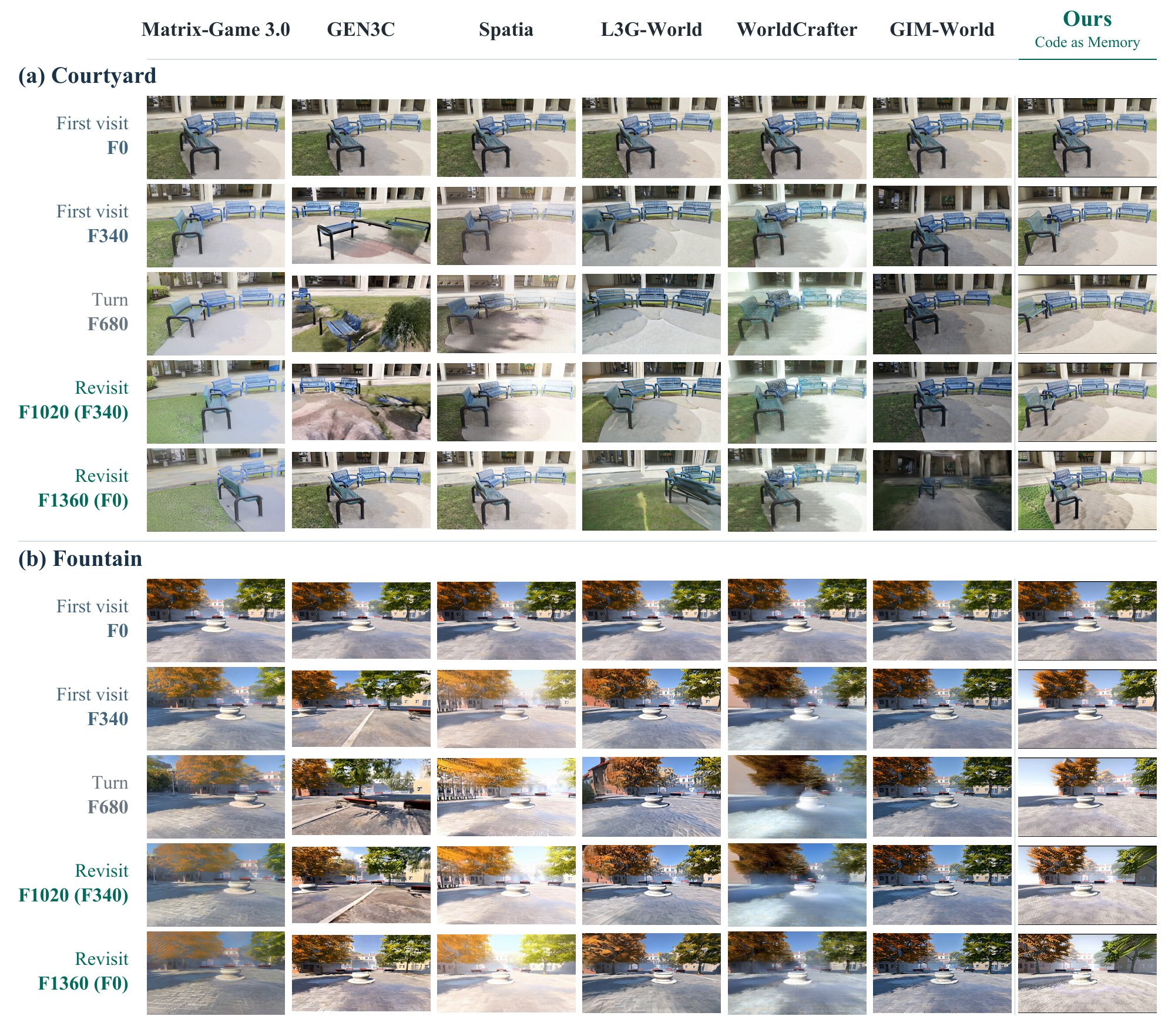}
  \caption{\textbf{Qualitative revisit comparison.} Top: Courtyard; bottom: Fountain. Columns compare methods; rows show outbound (F0, F340), turn (F680), and return views (F1020, F1360; matched first visits in parentheses).}
  \label{fig:revisit}
\end{figure}

\paragraph{Baselines.}
We compare Code as Memory against six representative baselines: Matrix-Game~3.0~\citep{wang2026matrixgame3}, GEN3C~\citep{ren2025gen3c}, Spatia~\citep{zhao2025spatia}, L3G-World~\citep{choi2026l3gworld}, WorldCrafter~\citep{yu2026worldcrafter}, and GIM-World~\citep{wei2026gimworld}. Methods in Table~\ref{tab:main} are grouped by memory mechanism and follow the same ordering as in Figure~\ref{fig:revisit}. We evaluate WorldCrafter in its Fast configuration and Matrix-Game~3.0 with its official per-clip normalization setting.

\paragraph{Metrics.}
\emph{Revisit self-consistency} is measured by PSNR, SSIM, and LPIPS between matched revisit and first-visit frames from the same generated rollout. \emph{Generation quality} uses VBench~\citep{huang2023vbenchcomprehensivebenchmarksuite} imaging-quality and aesthetic-quality scores computed over 69 uniformly sampled frames per video.

\subsection{Revisit Consistency and Generation Quality}
\label{sec:revisit}
Table~\ref{tab:main} summarizes the quantitative evaluation over 1,361 frames. Code as Memory achieves the highest SSIM (0.536) and demonstrates strong, competitive revisit self-consistency on PSNR (19.52~dB) and LPIPS (0.218) across the full trajectory. It also attains the highest imaging quality (0.713) and aesthetic quality (0.512) among all evaluated methods, confirming that proxy-conditioned synthesis with a frozen video backbone preserves strong visual fidelity over long-horizon rollouts. Scene-representation storage is analyzed separately in Section~\ref{sec:storage}.

Figure~\ref{fig:revisit} complements the aggregate scores with representative outbound, turn, and return views, enabling direct visual comparison of object presence, layout, and appearance across long-interval revisits.

\subsection{Scene Representation Size}
\label{sec:storage}

Code as Memory has the smallest reported scene representation in Table~\ref{tab:main}, averaging 22.46~KiB (0.022~MiB) per scene---\textbf{2 to 4 orders of magnitude smaller} than every evaluated baseline. In Table~\ref{tab:main}, the Rel.\ ($\times$) column divides each baseline's native primary-representation size by our unrounded mean (0.02193~MiB): the most compact baseline, L3G-World (14.74~MiB), is $6.7\times 10^2$-fold larger (nearly three orders of magnitude); GEN3C (42.97~MiB), WorldCrafter (88.62~MiB), Matrix-Game~3.0 (111.27~MiB), and GIM-World (137.51~MiB) are $2.0\times 10^3$- to $6.3\times 10^3$-fold larger (over three orders of magnitude); and Spatia (355.68~MiB) is $1.6\times 10^4$-fold larger (over four orders of magnitude). Together with the revisit results in Section~\ref{sec:revisit}, these measurements show that a compact executable scene program can support competitive generation quality across the evaluated 1,361-frame horizon. The program stores structural proxy geometry and materials, while the pretrained video generator supplies detailed appearance.

The size metric counts each method's \emph{primary native scene representation}, including geometric caches and latent retrieval banks with their camera poses. For Code as Memory, it counts the standalone scene-code file. Shared model weights, generation working caches, and conditioning state outside the primary representation are excluded.

\section{Limitations and Discussion}
\label{sec:limitations}

In Online generation, memory updates inherit uncertainty from partially observed scenes and synthesized frames. Incorrect geometry or object assignments can be written into \texttt{scene.py} and influence subsequent generation, while later updates may disturb previously established structure. Successful code execution alone does not verify scene correctness, and stable proxy geometry does not guarantee that the frozen video generator preserves appearance or fine details. The resulting feedback loop can therefore accumulate both representation and synthesis errors. Improving update validation and preserving established scene constraints are important directions for more reliable long-horizon exploration.

While compact scene code substantially reduces primary representation storage, each Online update step still incurs coding-agent, Blender rendering, and video-synthesis costs, so small code size does not by itself imply low GPU memory usage or real-time throughput. In addition, the current evaluation focuses on static scenes over a 1,361-frame horizon. Extending the framework and evaluation to dynamic environments, larger spatial extents, longer exploration trajectories, and multi-trajectory reuse remains an important direction for studying generalization, memory growth, and error accumulation under repeated updates.

\section{Conclusion}
Code as Memory organizes persistent scene information as compact scene code serving as an Implicit World Memory that can be incrementally updated and rendered from requested viewpoints. The training-free system supports Online incremental construction and generation as well as Offline rendering from completed memory, making scene reuse and structural persistence explicit. Because Code as Memory complements rather than competes with pretrained video generators and coding agents, this framework scales naturally on both ends: stronger video backbones directly improve visual synthesis quality, while stronger coding agents yield cleaner, more faithful scene code updates. On our 1,361-frame long-horizon revisit evaluation, standalone scene code averaging 22.46~KiB (0.022~MiB)---2--4 orders of magnitude ($6.7\times 10^2$- to $1.6\times 10^4$-fold) smaller than the 14.74--355.68~MiB primary representations of evaluated baselines---achieves the highest SSIM (0.536), competitive PSNR (19.52~dB), and the highest imaging and aesthetic quality (0.713 and 0.512). Extending code-based world memory to dynamic scenes, larger open environments, and multi-trajectory reuse is a promising direction for future work.

\clearpage
\phantomsection
\addcontentsline{toc}{section}{References}
\bibliographystyle{plainnat}
\bibliography{references}
\end{document}